\documentclass[letterpaper, 10 pt, conference]{ieeeconf}
\IEEEoverridecommandlockouts
\usepackage{graphicx}
\usepackage{amsmath}
\usepackage{amssymb}
\usepackage{booktabs}
\usepackage{multirow}
\usepackage{url}
\usepackage{balance}
\usepackage{capt-of}

\makeatletter
\let\@oldmaketitle\@maketitle
\renewcommand{\@maketitle}{\@oldmaketitle
  \begin{center}
    \includegraphics[width=\textwidth]{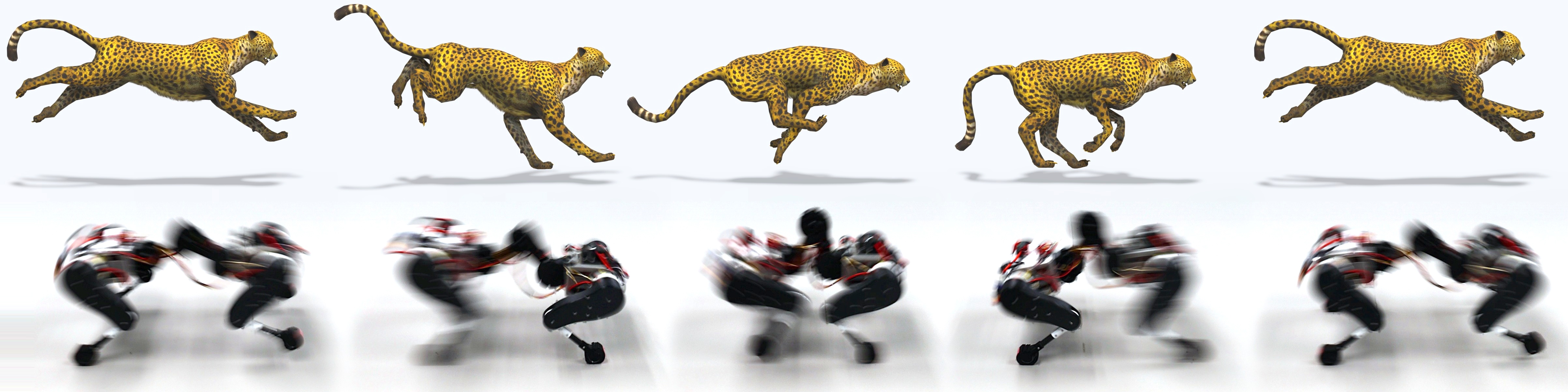}
    \captionof{figure}{One stride of a running cheetah (top, rendered animation) and of the quadruped robot bounding under the learned policy (snapshots at the bottom). Each column shows a corresponding phase, from an extended spine through forelimb stance, spinal flexion, and hindlimb stance back to extension. Cheetah model: ``my animated cheetah'' by dinomaster, CC BY 4.0.
}
    \label{fig:teaser}
  \end{center}
  \vspace{0.3cm}}
\makeatother

\title{\LARGE \bf
Learning When to Stiffen\rlap{:}\\
Online Spine Impedance Scheduling for Quadrupedal Bounding
}

\author{Yue Wang$^{1}$, Yanran Xu$^{1}$, Wenbo Wu$^{1}$, Zhaoxing Li$^{1}$, and Klaus-Peter Zauner$^{1}$
\thanks{$^{1}$Yue Wang, Yanran Xu, Wenbo Wu, Zhaoxing Li, and Klaus-Peter Zauner are with the School of Electronic and Computer Science, University of Southampton, United Kingdom.
        {\tt\small \{Yue.Wang, Y.Xu, Wenbo.Wu, Zhaoxing.Li, kpz\}@soton.ac.uk}}%
}

\begin{document}

\maketitle
\setcounter{figure}{1}
\thispagestyle{empty}
\pagestyle{empty}

\begin{abstract}
A galloping cheetah arches its back as its legs gather under its body, then straightens it as they stretch out. The back acts as a spring and adds length to every stride. Some legged robots mimic this motion with a flexible spine, but its stiffness is not adjusted in real time. Here we show that adjusting spinal stiffness and damping within the stride makes a bounding quadruped robot faster. A learned policy sets the gains of a three-degree-of-freedom spine and leaves the gait generator and leg controller unchanged. The robot is about 10\% faster in simulation than with the best fixed gains, and on hardware the improvement is even larger (42\% in the best case). The policy keeps the spine stiff around each touchdown and softens it later in the stance phase. In simulation, the spine does almost all of its positive work while a leg pair is on the ground. Both the degree of stiffness and its timing affect bounding speed.
\end{abstract}

\section{INTRODUCTION}
\label{sec:intro}
Quadruped mammals use elastic tissues in their back to store and return strain energy within a stride, thus reducing the energy cost of galloping~\cite{alexander1985elastic}. During high-speed locomotion, the spine flexes and extends in the sagittal plane while the fore and hind bodies approach and separate along the body axis~\cite{alexander1985elastic,schilling2006sagittal,bertram2008motions} (Fig.~\ref{fig:teaser}). Sagittal bending of the spine increases stride length and contributes to hindlimb retraction before touchdown~\cite{schilling2006sagittal}. These findings have motivated compliant robotic spines built with springs or elastic material~\cite{folkertsma2012parallel,zhang2013bio} and actively driven spines that coordinate trunk motion with the legs~\cite{khoramshahi2013benefits,wang2024stray, bohlinger2026evaluation}. Experiments show that spinal structure affects bounding speed and energy efficiency~\cite{lei2022effects}. The appropriate spinal stiffness depends on the running speed~\cite{chen2017effect} and the gait type~\cite{tsujita2011study,okada2023trunk}, and bounding speed is sensitive to both stiffness and damping~\cite{wang2025sparc}.
However, touchdown, compression, and propulsion impose different loads on the trunk within every stride, and accordingly any constant setting of spinal stiffness and damping is a compromise among these phases.

This poses the central question of the present work: Would it be beneficial to adjust spinal stiffness and damping within each stride?  In this letter, we study this question with a reinforcement learning policy that---within each stride---adjusts the spine parameters, while the gait parameters remain fixed.
Experimental results show that the policy, by keeping the spine stiff around the touchdowns of the front and hind legs and softening it later in each stance phase, makes the robot up to 42\% faster than with the best fixed parameter setting, at the cost of reducing efficiency by 4--14\%. The training code and the trained policy will be made publicly available upon publication.

\section{RELATED WORK}
\label{sec:related}

\begin{figure*}[ht]
  \centering
  \includegraphics[width=\textwidth]{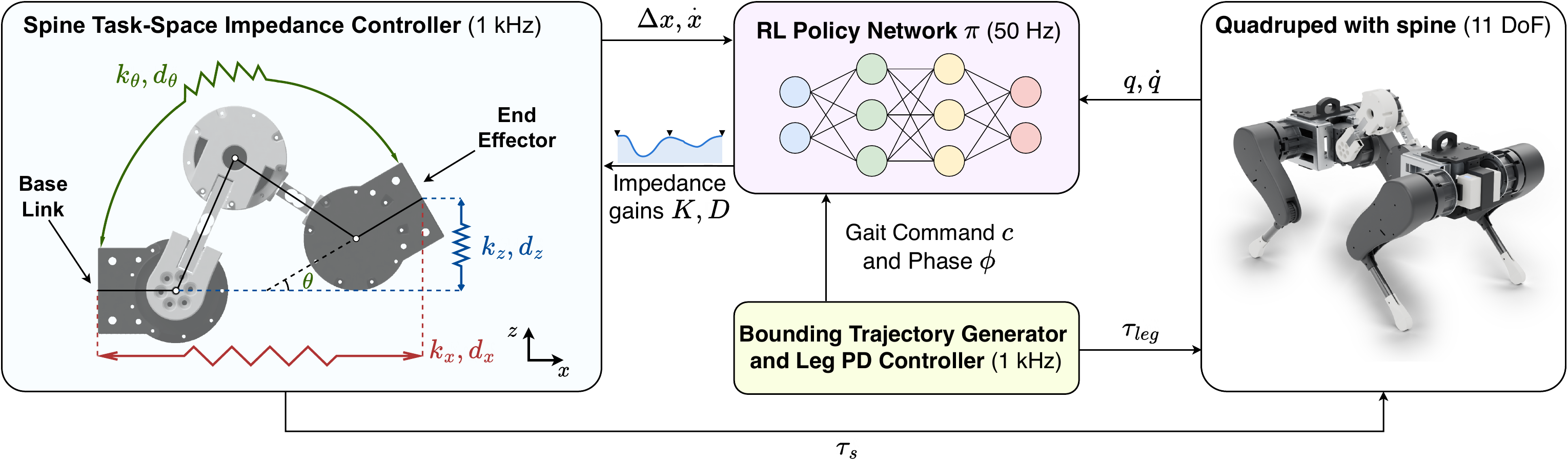}
  \caption{Control architecture. The gait generator maps the command $c$ to phase-indexed foot trajectories that the leg controllers track at 1\,kHz. Every 20\,ms, the policy $\pi$ maps the gait command, the gait phase, and joint and spine measurements to variable spine impedance gains $K$ and $D$, and then the spine controller calculates the required spine torques $\tau_s$  at 1\,kHz.}
  \label{fig:control}
  \vspace{-0.3cm}
\end{figure*}

The back muscles of trotting dogs are active twice per stride~\cite{ritter2001epaxial}. This activity stabilizes the trunk against the inertia of the body~\cite{schilling2010function}. During galloping, the activity of the same muscles lasts through the stance of the trailing hind leg and is consistent with extending the spine~\cite{schilling2010function}, which lengthens the stride~\cite{schilling2006sagittal}. Several quadruped robots have been built with a spine. For example, spines made with springs or elastic materials~\cite{folkertsma2012parallel,zhang2013bio,ye2023novel} have been found to reduce power consumption, improve leg coordination, and absorb landing impact. The stiffness of the spine affects running speed and energy efficiency~\cite{chen2017effect,wang2025sparc}. Some spines are driven by actuators that follow predefined trajectories~\cite{khoramshahi2013benefits,eckert2015comparing,duperret2017empirical,li2023dynamic}. Trajectory optimization has also been used to plan the motion of quadruped robots with a spine~\cite{caporale2023twisting}. However, none of these approaches adjusts the stiffness and damping of the spine within the stride, whereas mammals change the tension of their back muscles within each stride to stabilize and extend the trunk. The effect of such an adjustment on the performance of quadruped robots remains underexplored. 

Fixed stiffness and damping can be tuned by a grid search on the robot, but gains that change with the state of the gait cycle cannot. Reinforcement learning (RL) can produce such state-dependent controllers from interaction with the environment, and quadruped policies trained with RL have been deployed on hardware~\cite{tan2018sim,rudin2022learning}. Many of these policies map commands and proprioceptive measurements directly to joint-angle targets~\cite{hwangbo2019learning,lee2020learning,hoeller2024anymal}. Others adjust the parameters of a gait generator or add corrections to a nominal controller~\cite{iscen2018policies,johannink2019residual,jenelten2024dtc,zhang2024synloco}. In each case, the policy outputs motion targets or torques, and the gains of the joint-level controller stay constant. Learning-based spine control has followed the same pattern. Policies have learned a spine angle coupled to the leg end-point trajectories~\cite{bhattacharya2019learning}, residual spine extension, bending, and twisting commands~\cite{wang2024stray}, and spine joint targets within an end-to-end controller~\cite{li2026scheetah}. In all of these controllers, the spine tracks the targets with fixed low-level gains, so the policy sets the target positions of the spine but not its stiffness and damping, which determine how the spine motion is coordinated with the motion of the legs.

Learned policies can also adjust impedance directly. In manipulation tasks with physical contact~\cite{buchli2011learning,martin2019variable} and in single-leg hopping~\cite{bogdanovic2020learning}, such policies set the impedance that governs how a limb responds to contact with the environment. On a quadruped, a whole-body controller has used a Cartesian impedance with fixed gains to balance the trunk compliantly as a single body~\cite{fahmi2019passive}. In contrast, an articulated spine couples the fore and hind bodies inside the robot. The load on the spine changes as the two leg pairs alternate between stance and swing, so the suitable spinal impedance can depend on both the gait phase and the measured motion of the two bodies. To our knowledge, no prior work has used a learned policy to adjust spinal stiffness and damping dynamically, or compared such a policy on hardware with fixed spinal gains tuned for each gait frequency.

\section{ROBOT AND BASE CONTROLLER}
\label{sec:system}

\subsection{Robot Platform}
\label{sec:platform}
Fig.~\ref{fig:control} shows the overall control and hardware architecture. Our robot platform is a 7.1\,kg quadruped, including a 1.3\,kg articulated spine module, which connects the fore and hind bodies of the robot. We adopt the spine design of~\cite{wang2025sparc} because its stiffness and damping can be adjusted in real time, which this study requires. Each body carries two legs with a hip and a knee joint, and the knee joints are driven through timing belts to reduce leg inertia. The spine is a planar serial chain of three revolute joints with parallel axes normal to the sagittal plane (see the diagram on the left of Fig.~\ref{fig:control}). Coordinated rotation of these joints bends the spine and also extends and compresses it axially in the sagittal plane. CyberGear (Xiaomi, \mbox{www.mi.com}) quasi-direct-drive actuators are used to drive all joints. The gait generator and the leg and spine controllers run at 1\,kHz on an onboard STM32G473 (STMicroelectronics, \mbox{www.st.com}) microcontroller, which also runs the policy inference at 50\,Hz.

\subsection{Gait Generator and Leg Controller}
\label{sec:gait}
An open-loop trajectory generator produces the bounding gait. A gait command $c$ specifies the gait frequency $f$ and the stride length, duty factor $\beta_i$, and step height of each leg pair $i\in\{\mathrm{F},\mathrm{H}\}$. The generator has a single state, the gait phase $\phi$, which it advances in every control step of $\Delta t=1$\,ms and wraps to $[0,2\pi)$. Its outputs are the desired foot positions $p_\mathrm{F}^d$ and $p_\mathrm{H}^d$ of the front and hind leg pairs,
\begin{equation}
\begin{aligned}
\phi_{k+1}&=\phi_k+2\pi f\,\Delta t,\\
\begin{bmatrix} p_\mathrm{F}^d \\ p_\mathrm{H}^d \end{bmatrix}_k
&=\begin{bmatrix} \mathcal{G}_\mathrm{F}(\phi_k;\,c) \\ \mathcal{G}_\mathrm{H}(\phi_k+\pi;\,c) \end{bmatrix}.
\end{aligned}
\label{eq:gait}
\end{equation}
The hind pair thus runs half a cycle apart from the front pair. Each map $\mathcal{G}_i$ lifts the foot along an arc of the commanded step height during the first $1-\beta_i$ of its cycle (swing) and moves it backward by the stride length during the remaining fraction $\beta_i$ (stance). The two legs of a pair move together. The desired foot positions are converted to joint positions through inverse kinematics and tracked by joint PD controllers.

\subsection{Spine Impedance Controller}
\label{sec:spine_control}
The spine controller regulates the relative motion of the two bodies through task-space impedance control~\cite{wang2025sparc}. Its task-space pose $\mathbf{x}=[x,z,\theta]^\top$ contains the axial (horizontal in the hind-body frame) position, vertical position, and pitch angle of the fore body relative to the hind body. The controller models the spine as a three-joint serial chain fixed to the hind body. The rigid-body equation of motion of this chain is
\begin{equation}
M_s(q_s)\ddot{q}_s + h_s(q_s,\dot{q}_s) = \tau_s + J_s^\top F_\mathrm{ext},
\label{eq:eom}
\end{equation}
where $q_s\in\mathbb{R}^3$ are the spine joint positions, $M_s\in\mathbb{R}^{3\times3}$ is the mass matrix, $h_s\in\mathbb{R}^3$ collects the Coriolis and gravity torques, $\tau_s\in\mathbb{R}^3$ are the spine joint torques, $J_s\in\mathbb{R}^{3\times3}$ is the task Jacobian with $\dot{\mathbf{x}}=J_s\dot{q}_s$, and $F_\mathrm{ext}\in\mathbb{R}^3$ is the external task-space force on the fore body. The controller computes
\begin{equation}
\tau_s = h_s + J_s^\top \big( -K\Delta\mathbf{x} - D\dot{\mathbf{x}} - \Lambda\dot{J}_s\dot{q}_s \big),
\label{eq:imp}
\end{equation}
where $\Delta\mathbf{x}=\mathbf{x}-\mathbf{x}_d$ is the displacement from the fixed equilibrium $\mathbf{x}_d=[0.22\,\mathrm{m},0,0]^\top$ and $\Lambda=(J_sM_s^{-1}J_s^\top)^{-1}$ is the operational-space inertia. The diagonal matrices $K=\mathrm{diag}(k_x,k_z,k_\theta)$ and $D=\mathrm{diag}(d_x,d_z,d_\theta)$ set the stiffness and damping independently along the axial, vertical, and pitch axes. The gains are defined in task space because each of these three motions involves all three joints. Joint-space gains would couple the axial and bending stiffness and change with the posture of the spine. Substituting Eq.~(\ref{eq:imp}) into Eq.~(\ref{eq:eom}) gives the closed-loop task-space dynamics
\begin{equation}
\Lambda\ddot{\mathbf{x}} + D\dot{\mathbf{x}} + K\Delta\mathbf{x} = F_\mathrm{ext}.
\label{eq:closed}
\end{equation}
The spine therefore behaves as a virtual spring--damper system, and its stiffness and damping can be adjusted directly through $K$ and $D$, respectively.

\section{POLICY LEARNING}
\label{sec:learning}

\subsection{Observation and Action}
\label{sec:policy}
The gait generator and the leg controllers keep their parameters fixed, and a policy $\pi$ updates the six spine gains in Eq.~(\ref{eq:imp}) every 20\,ms.

The action $a_t\in[-1,1]^6$ is mapped logarithmically onto the gain vector $\kappa=[k_x,k_z,k_\theta,d_x,d_z,d_\theta]$, so equal action steps give equal relative changes in gain. The gains are bounded by $k_x\in[800,2800]$\,N/m, $k_z\in[390,2750]$\,N/m, $k_\theta\in[7.4,26]$\,N\,m/rad, $d_x\in[9,50]$\,N\,s/m, $d_z\in[5,20]$\,N\,s/m, and $d_\theta\in[0.1,0.2]$\,N\,m\,s/rad. These bounds are set from the gains used in earlier bounding experiments on this robot and from the torque limit of the spine actuators.

The observation contains the gait phase $\phi$, encoded as $(\sin\phi,\cos\phi)$, which lets the gains vary within the stride, and the gait command $c$, which tells the policy the commanded frequency and stride. It also contains the spine displacement $\Delta\mathbf{x}$ and velocity $\dot{\mathbf{x}}$ over the last eight policy steps, the positions and velocities of the eleven joints, the current gains, and the previous action. All of these signals are obtained on board from proprioception and the gait generator, without relying on external sensing.

\subsection{Reward}
\label{sec:reward}
Forward speed carries the largest weight in the reward so that the policy makes full use of the spine to run fast. A small penalty on electrical power keeps the energy consumption in a reasonable range, and small penalties on the roll and pitch rates of the two bodies and on the change of the action between policy steps help keep the bounding steady. The per-step reward is
\begin{equation}
\begin{aligned}
r_t ={}& 2v - 0.15\,\bar{P} + 0.5\\
&- 0.005\lVert\omega_{xy}\rVert^2 - 0.01\lVert a_t-a_{t-1}\rVert^2,
\end{aligned}
\label{eq:reward}
\end{equation}
where $v$ is the forward speed of the hind body, $\bar{P}=P_\mathrm{el}/(mg)$ is the modeled electrical power of the eleven motors normalized by the robot weight, and $\omega_{xy}$ stacks the roll and pitch rates of both bodies. The constant keeps the reward positive during sustained bounding. An episode ends early when either body tilts by more than 60$^\circ$ or leaves the height range of 0.08 to 0.6\,m.

\subsection{Training}
\label{sec:training}
To reduce the sim-to-real gap, we first identify ten simulator parameters from more than 50 earlier bounding trials on the robot. Six of them are the friction, damping, and armature of the leg joints and of the spine joints. The other four are a torque scale for the legs, the command delays of the leg and spine motors, and the inertia of the fore body. Each hardware trial is rerun in simulation with its recorded gait command and spine gains. We then compare each simulated run with the measured one. The comparison uses the forward speed, the mean and fluctuation of the leg power, and the oscillation of the leg joint angles, the spine motion, and the spine power within a stride. For each oscillation, it compares the size and the moment of the peak. The covariance matrix adaptation evolution strategy (CMA-ES)~\cite{hansen2016cma} adjusts the parameters to minimize the sum of squared, normalized differences over all trials. With the identified parameters, the simulator reproduces the mean leg power within 2\%, but it under-predicts the forward speed by about 13\% and the amplitude of the spine velocity by about 23\%. Domain randomization during training covers this remaining error.

The policy is trained in Isaac Lab~\cite{mittal2025isaac}, where the simulated robot runs the same gait generator and controllers as the hardware. Training randomizes most of the identified parameters around their fitted values, as well as the timing of the gain updates and the sensor noise. The gait command is resampled every few seconds, and its frequency lies between 2.4 and 3.6\,Hz. We use the proximal policy optimization (PPO)~\cite{schulman2017proximal} implementation of skrl~\cite{serrano2023skrl} with 4096 parallel environments. Table~\ref{tab:train} lists the randomization ranges, network sizes, and PPO settings. At every 1\,kHz control step, the spine controller in Eq.~(\ref{eq:imp}) needs $M_s$, $h_s$, $J_s$, and $\dot{J}_s\dot{q}_s$ in each environment. CPU libraries such as Pinocchio~\cite{carpentier2019pinocchio} and RBDL~\cite{felis2017rbdl} become a bottleneck at this scale, so we compute these quantities with the batched GPU library BARD~\cite{wang2026batched}.

\begin{table}[t]
\caption{Training settings}
\label{tab:train}
\centering
\footnotesize
\setlength{\tabcolsep}{2.5pt}
\begin{tabular}{@{}ll@{\hspace{8pt}}ll@{}}
\toprule
\multicolumn{2}{@{}c}{Domain randomization} & \multicolumn{2}{c@{}}{PPO} \\
\cmidrule(r{4pt}){1-2}\cmidrule(l){3-4}
Leg torque & $\times[0.87,1.09]$ & Policy MLP & 128, 64 \\
Torque limit & $\times[0.85,1.0]$ & Value MLP & 256, 128, 64 \\
Leg PD gains & $\times[0.8,1.2]$ & Activation & ELU \\
Joint friction & $\times[0.5,1.5]$ & Rollout length & 24 steps \\
Fore-body inertia & $\times[0.74,1.37]$ & Epochs & 5 \\
Leg motor delay & $[5,13]$\,ms & Minibatches & 4 \\
Spine motor delay & $[0,4]$\,ms & Discount & 0.99 \\
Gain delay & $[20,60]$\,ms & GAE $\lambda$ & 0.95 \\
Gain time constant & $[10,40]$\,ms & Clip ratio & 0.2 \\
Joint noise & $\sigma=0.003$\,rad & Entropy weight & 0.01 \\
Joint offset & $\pm0.005$\,rad & Learning rate & $5{\times}10^{-4}$ \\
\bottomrule
\end{tabular}
\end{table}

\section{EXPERIMENTAL RESULTS}
\label{sec:results}

To test whether adjusting spinal stiffness and damping online makes bounding faster than keeping them fixed, we compare policy-controlled gains with fixed gains in simulation (Section~\ref{sec:sim}) and on the robot (Section~\ref{sec:compare}). Sections~\ref{sec:schedule} to~\ref{sec:timing} examine how the policy varies the gains within a stride, how the robot's stride differs from that under fixed gains, and whether the timing of the gains matters.

\subsection{Experimental Setup}
\label{sec:setup}
\begin{figure}[t]
  \centering
  \includegraphics[width=\linewidth]{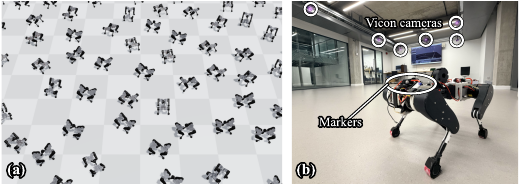}
  \caption{Training and test environments. (a) Parallel training of the policy in Isaac Lab. (b) Hardware test area. Vicon cameras on the ceiling track reflective markers on the fore body.}
  \label{fig:setup}
\end{figure}

The policy-controlled gains and the fixed gains are tested with the same bounding gait. We tuned this gait heuristically on the robot at 3.1\,Hz. Its stride length, duty factor, and step height were chosen to suit the mass of the robot and the response of the leg motors. Apart from the frequency, the gait is the same in every trial, so the trials differ only in how the six spine gains in $\kappa$ are set. The policy updates them every 20\,ms, whereas fixed gains stay constant. All trials run at 2.9, 3.1, and 3.3\,Hz.

\subsubsection{Policy-Controlled Gains}
The policy keeps the gains within the range given in Section~\ref{sec:policy}. In simulation, we test the policies trained with different random seeds in Section~\ref{sec:training} (Fig.~\ref{fig:setup}(a)). On the robot, we deploy the policy that is fastest at 3.3\,Hz in simulation and use the same weights at every gait frequency. One inference on the microcontroller takes 1.4\,ms. A first-order filter with a 20\,ms time constant smooths the gains, ensuring continuous torque commands to the motors. 

\begin{figure}[t]
  \centering
  \includegraphics[width=\linewidth]{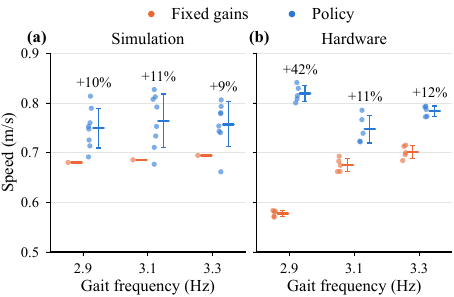}
  \caption{Speed with the policy and with fixed gains. (a) Simulation, with the eight policies trained with different random seeds and the single set of fixed gains optimized at each frequency as dots. (b) Hardware, with five trials of the policy and five of the best fixed gains (the fastest cell of the hardware grid search) as dots. Error bars next to the dots show the mean and standard deviation, and the percentages give the mean speed gain with the policy.}
  \label{fig:hw_compare}
\end{figure}

\begin{figure}[t]
  \centering
  \includegraphics[width=\linewidth]{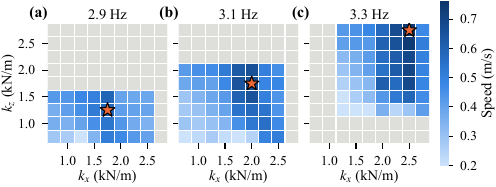}
  \caption{Speed of the fixed-gain grid search on hardware at (a) 2.9, (b) 3.1, and (c) 3.3\,Hz, with $k_\theta$, $d_x$, $d_z$, and $d_\theta$ held at 26\,N\,m/rad, 9\,N\,s/m, 6\,N\,s/m, and 0.15\,N\,m\,s/rad. Stars mark the fastest cell at each frequency. Grey cells were not tested because the search followed the speed gradient.}
  \label{fig:grid}
  \vspace{-0.3cm}
\end{figure}

\begin{figure*}[t]
  \centering
  \includegraphics[width=\textwidth]{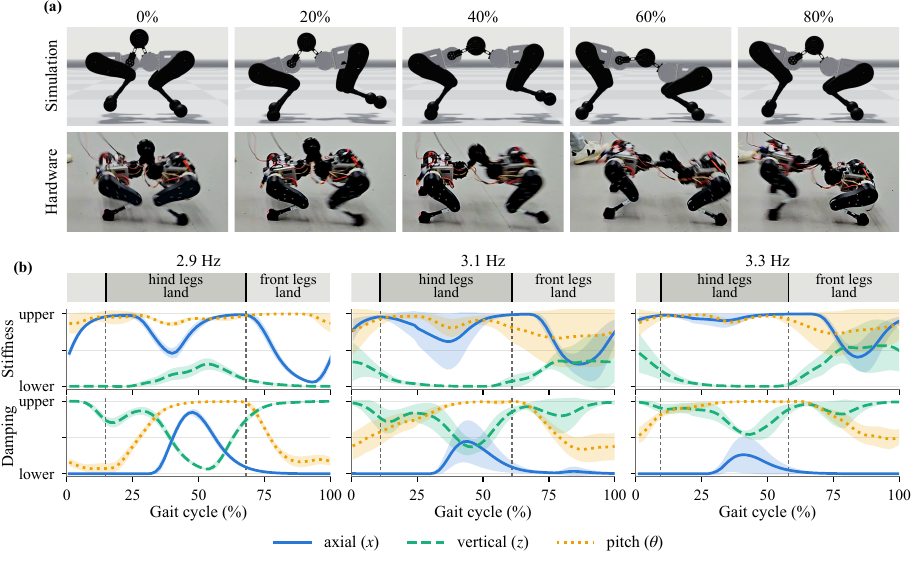}
  \caption{One stride under the learned schedule. The gait cycle starts when the front legs lift off (0\%). The policy keeps the axial stiffness $k_x$ high around both touchdowns and lowers it later in each stance phase. (a) Snapshots at 3.1\,Hz in simulation (top) and from a 30\,fps video of a hardware trial (bottom). (b) Stiffness and damping gains applied on hardware, normalized to their bounds on a logarithmic scale. The bars above the plots start at the touchdowns estimated in simulation. Lines and bands show the mean and SD over 38, 41, and 44 strides from five trials.}
  \label{fig:phase}
  \vspace{-0.3cm}
\end{figure*}

\subsubsection{Fixed Gains}
In simulation, all six fixed gains are optimized at each frequency. On the robot, they are searched again, because fixed gains that are fast in simulation lose much of their speed there (Section~\ref{sec:compare}). To keep the number of hardware trials manageable, this search varies only $k_x$ and $k_z$ and holds $k_\theta$, $d_x$, $d_z$, and $d_\theta$ constant at the values given in Fig.~\ref{fig:grid}. In simulation, also tuning these four gains raises the fastest speed of this search by at most 6\%. On hardware, the fastest trial at each frequency is repeated five more times, and we refer to these repeats as the best fixed gains.

\subsubsection{Evaluation}
In simulation, all trials use the identified physical parameters, and we measure the average speed over 10\,s after a 3\,s warm-up. On the robot, each trial starts from standing with fixed gains, and in policy-controlled trials, the policy takes over within 1\,s after the gait starts. The robot then runs across a motion-capture area comprising 12 Vero (Vicon Motion Systems Ltd., \mbox{www.vicon.com}) cameras (Fig.~\ref{fig:setup}(b)), where its speed is measured as the horizontal velocity of the fore body along its path. The average speed is computed over a 3\,s evaluation window that ends 0.5\,s before the gait is stopped. The bounding motion is steady throughout this window.

\subsection{Policy versus Optimized Fixed Gains in Simulation}
\label{sec:sim}
In simulation, the optimized fixed gains are found by CMA-ES, which tests 1440 gain sets per frequency, and the policies are trained with eight random seeds (Fig.~\ref{fig:hw_compare}(a)).

On average, the robot is 10.1\%, 11.4\%, and 9.0\% faster with the policies than with the optimized fixed gains at 2.9, 3.1, and 3.3\,Hz. The policy-controlled and fixed gains share the same bounds, so the advantage comes from varying the gains within the stride. The robot is faster with seven of the eight policies at every frequency, and with the remaining one it is 1.3\% slower at 3.1\,Hz and 4.8\% slower at 3.3\,Hz. The speed differs between the policies because their seeds set different initial network weights and random draws in training. The eight policies learn nearly the same $k_x$ profile within the stride but differ in $k_z$ and $k_\theta$ (Section~\ref{sec:schedule}). Their mean $k_x$ rises from 1776 to 2146\,N/m and their mean $k_z$ from 653 to 836\,N/m between 2.9 and 3.3\,Hz. Under the policies, the spine bends less than under the fixed gains, with a pitch excursion of 15--17$^\circ$ compared with 21--23$^\circ$.

\subsection{Policy versus Best Fixed Gains on Hardware}
\label{sec:grid}\label{sec:compare}
On the robot, the $k_x$ and $k_z$ of the fixed gains are found by a grid search in 131 trials over the three frequencies (Fig.~\ref{fig:grid}). The fastest cell becomes stiffer as the frequency rises, from $(k_x,k_z)=(1750,1250)$\,N/m at 2.9\,Hz to $(2000,1750)$\,N/m at 3.1\,Hz and $(2500,2750)$\,N/m at 3.3\,Hz, where $k_z$ reaches its upper bound. In simulation, the fastest cells of the same grid all lie at $k_x=1500$\,N/m, and on the robot these cells reach only 52--70\% of the speed predicted by simulation. Under the learned policy, the robot reaches 90--109\% of the predicted speed.

The best fixed gains reach $0.578\pm0.006$, $0.675\pm0.013$, and $0.702\pm0.013$\,m/s (mean $\pm$ standard deviation, SD). With the learned policy, the robot is faster than with the best fixed gains at all three frequencies (Fig.~\ref{fig:hw_compare}(b)). It reaches $0.819\pm0.016$, $0.747\pm0.028$, and $0.784\pm0.010$\,m/s at 2.9, 3.1, and 3.3\,Hz, which is 42\%, 11\%, and 12\% faster (95\% confidence intervals of 38--45\%, 6--16\%, and 9--14\%). At each frequency, the slowest of the five policy trials is faster than every fixed-gain trial at that frequency.

\subsection{Gain Schedule within the Stride}
\label{sec:schedule}
The policy keeps the spine stiff around each touchdown and softens it later in the stance phase (Fig.~\ref{fig:phase}). At all three frequencies, the axial stiffness $k_x$ is near its upper bound of 2800\,N/m around both touchdowns and drops about a quarter of a cycle after each touchdown. The drop after the front-pair touchdown is the larger one and reaches 866, 1198, and 1391\,N/m at 2.9, 3.1, and 3.3\,Hz. The drop after the hind-pair touchdown is smaller and nearly vanishes at 3.3\,Hz. The vertical stiffness $k_z$ stays near its lower bound and the pitch stiffness $k_\theta$ near its upper bound for most of the stride, and at 3.1 and 3.3\,Hz both move toward the middle of their range while $k_x$ drops. These two gains follow different profiles in simulation and differ between seeds, so only their mean levels are compared across frequencies below.

The damping gains also change within the stride. The axial damping $d_x$ stays at its lower bound of 9\,N\,s/m for most of the stride and rises only after the hind-pair touchdown, to 38, 22, and 16\,N\,s/m at 2.9, 3.1, and 3.3\,Hz. The vertical damping $d_z$ stays near its upper bound except for a dip after the hind-pair touchdown, which is deepest at 2.9\,Hz, and the pitch damping $d_\theta$ drops after the front-pair touchdown and returns to its upper bound after the hind-pair touchdown.

As the gait frequency increases, the policy raises its mean stiffness, as the fastest fixed gains in Section~\ref{sec:grid} do. Its mean $k_x$ measured on the robot rises from 2017 to 2439\,N/m between 2.9 and 3.3\,Hz, close to the 1750 to 2500\,N/m of the fastest fixed gains, and its softer phase in stance becomes shorter (Fig.~\ref{fig:phase}(b)). Its mean $k_z$ rises from 467 to 744\,N/m but stays well below the 1250 to 2750\,N/m of the fastest fixed gains. Its mean $k_\theta$ stays between 21.7 and 24.4\,N\,m/rad at all three frequencies, close to the 26\,N\,m/rad used in the grid. The same trend appears in simulation (Section~\ref{sec:sim}), where the policy learned it independently of the hardware grid. With one set of weights, the policy adjusts its stiffness to the gait frequency, whereas the fixed gains were searched separately at each frequency.

\begin{figure}[t]
  \centering
  \includegraphics[width=\linewidth]{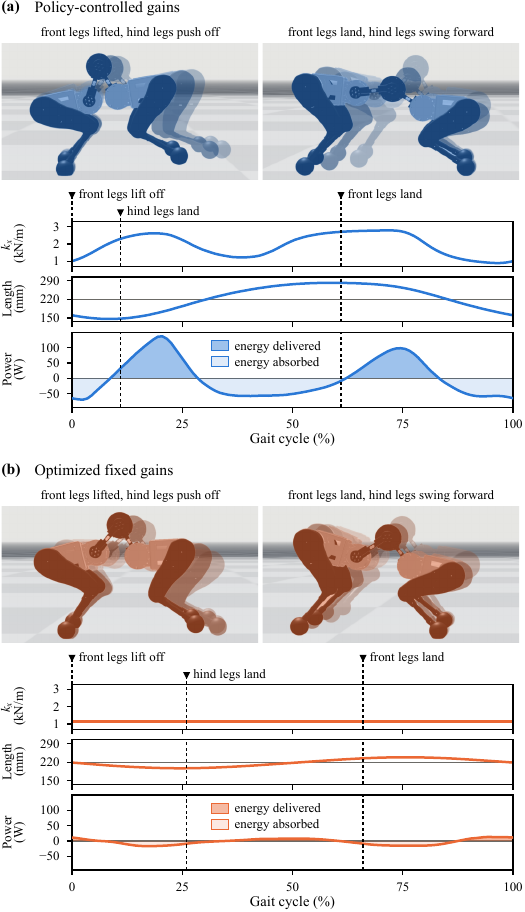}
  \caption{Policy-controlled and optimized fixed gains in simulation at 3.1\,Hz. The images are stroboscopic views of the two stance phases. Below them, the plots (from top to bottom) show the axial stiffness $k_x$, the spine length, and the mechanical power of the spine motors over one gait cycle starting at the front liftoff. (a) With the policy, the spine extends while the hind legs push off and shortens after the front legs land, and it delivers power both times. (b) With the fixed gains, the spine moves less and exchanges much less energy.}
  \label{fig:mech}
  \vspace{-0.3cm}
\end{figure}

\subsection{Stride Analysis}
\label{sec:motion}
We also compare the strides of the robot controlled by the policy and by the optimized fixed gains in simulation (Fig.~\ref{fig:mech}). With the policy-controlled robot, the spine is fully extended at the instant the front legs land (276--278\,mm, compared with its equilibrium length of 220\,mm), and its axial stiffness $k_x$ is large (2640--2710\,N/m). The large stiffness lets the spine swing the hind body forward. During this swing, the stiffness gradually decreases and becomes soft (down to 850--1000\,N/m), so the inertia of the hind body can squeeze the spine to a fully compressed position (152--155\,mm), which is also when the hind legs land. At this instant, the stiffness is large again (2180--2410\,N/m), so the spine pushes the fore body forward. Similarly, the stiffness then decreases (down to 1060--1590\,N/m) and is large again when the spine is fully extended and the front legs land. The ranges above span the three gait frequencies. With the optimized fixed gains, the spine follows the same pattern, but much less energetically. It is 235--242\,mm long when the front legs land and 195--197\,mm long when the hind legs land. Its stiffness $k_x$ stays at 1150--1470\,N/m. The spine motors deliver only 0.75--0.96\,J of positive work per stride. In contrast, the policy-controlled spine releases 8.2--8.6\,J per stride as it returns to its equilibrium length after each landing. It absorbs 7.1--8.5\,J as it moves away from this length before the next landing. Although the net work stays small, 93--99\% of the released energy is delivered while either the front legs or hind legs are on the ground.

Despite the large spine motion, the stride does not become dramatically longer. The spine acts as a spring that connects the two bodies, and a spring pulls or pushes on both of its ends. When the front legs land, the stretched spine contracts and pulls the two bodies toward each other. It swings the hind body forward, but it also pulls the fore body on the front legs back, so this body almost stops (below 0.1\,m/s, compared with a minimum of 0.29--0.51\,m/s under the optimized fixed gains). The same happens to the hind body when the hind legs land and the compressed spine extends. As a result, the stride is only 20--25\,mm (9--11\%) longer than with the optimized fixed gains.

On hardware, the spine moves as in simulation. Under the policy, the measured axial spine velocity and fore-body speed closely follow the simulated ones over the gait cycle (correlation coefficients of 0.88--0.90 and 0.91--0.94). As in simulation, the spine extends and compresses more and bends less with the policy than with the best fixed gains, and the stride is longer at all three frequencies (Table~\ref{tab:stride}). The spine motors deliver 4.2--4.3\,J per stride, compared with 1.0--2.7\,J. At 2.9\,Hz the stride is the longest, which outweighs the lower stride rate, so with the policy the robot is fastest at the lowest of the three frequencies.

\begin{table}[t]
\caption{Stride and spine motion on hardware}
\label{tab:stride}
\centering
\footnotesize
\setlength{\tabcolsep}{2.5pt}
\begin{tabular}{@{}lcccccc@{}}
\toprule
 & \multicolumn{2}{c}{2.9\,Hz} & \multicolumn{2}{c}{3.1\,Hz} & \multicolumn{2}{c}{3.3\,Hz} \\
\cmidrule(lr){2-3}\cmidrule(lr){4-5}\cmidrule(l){6-7}
 & Policy & Fixed & Policy & Fixed & Policy & Fixed \\
\midrule
Stride distance (m) & 0.282 & 0.199 & 0.241 & 0.218 & 0.237 & 0.213 \\
Axial excursion (mm) & 113 & 77 & 103 & 92 & 99 & 71 \\
Pitch excursion ($^\circ$) & 14 & 22 & 17 & 22 & 17 & 29 \\
\bottomrule
\end{tabular}
\end{table}

\begin{table}[t]
\caption{Speed in simulation with replayed policy gains}
\label{tab:replay}
\centering
\footnotesize
\begin{tabular}{@{}lccc@{}}
\toprule
Speed (m/s) & 2.9\,Hz & 3.1\,Hz & 3.3\,Hz \\
\midrule
Policy & 0.77 & 0.83 & 0.81 \\
Fixed gains & 0.68 & 0.69 & 0.70 \\
\midrule
Replay & 0.75 & 0.74 & 0.75 \\
Replay (with 40\,ms delay) & 0.58 & 0.45 & 0.50 \\
\midrule
Policy averages & 0.54 & 0.49 & 0.38 \\
Policy averages (only $k_x$ replayed) & 0.60 & 0.72 & 0.74 \\
\bottomrule
\end{tabular}
\end{table}

\subsection{Timing Analysis}
\label{sec:timing}
The policy uses feedback of the robot state to adjust the spine gains in real time. To test how much the timing of these adjustments matters, we record the stiffness and damping trajectories that the deployed policy generates over the gait cycle, averaged over many strides, and replay them in simulation without feedback. With the timing that gives the highest speed, the replayed trajectories make the robot only 2--11\% slower than the policy (Table~\ref{tab:replay}). When we delay the same trajectories by only one eighth of a cycle (about 40\,ms), the robot slows to 0.45--0.58\,m/s, which is slower than with the optimized fixed gains (0.68--0.70\,m/s), while still drawing 90--109\,W of electrical power, compared with 70--77\,W under the fixed gains. To see whether the timing of the axial stiffness $k_x$ alone matters, we hold all six gains constant at the average values of the policy over the gait cycle, which makes the robot slow (0.38--0.54\,m/s). Letting only $k_x$ follow its recorded trajectory raises the speed to 0.60--0.74\,m/s, close to the full replay at 3.1 and 3.3\,Hz. The speed gain therefore depends on when the spine stiffens.

\section{DISCUSSION AND CONCLUSION}
\label{sec:discussion}\label{sec:conclusion}
The results answer the question posed in Section~\ref{sec:intro}. Adjusting spinal stiffness and damping within the stride lengthens the stride and makes the robot faster than with the best fixed gains. The policy changes only the six spinal gains and leaves the gait generator and the low-level controllers unchanged. In simulation, the robot is 9--11\% faster with the policy than with fixed gains optimized at each frequency. With the policy, the real robot is 42\%, 11\%, and 12\% faster than with the best fixed gains at 2.9, 3.1, and 3.3\,Hz. The policy keeps the spine stiff around each touchdown and softens it later in the stance phase. In simulation, the spine does almost all of its positive work while a leg pair is on the ground, and shifting the same schedule by about 40\,ms removes the speed gain. Replayed without feedback at the right time, this schedule is nearly as fast as the policy itself, so the speed gain comes mostly from the timing of the gains, and learning is how this timing is found. The policy also raises its mean stiffness with the gait frequency, as the fastest fixed gains do.

This frequency trend is consistent with the earlier finding that the most energy-efficient spinal stiffness increases with running speed~\cite{chen2017effect}. The schedule within the stride relates to observations in animals. The back muscles of dogs are active in bursts within each stride~\cite{ritter2001epaxial,schilling2010function}, and the sagittal motion of the spine increases stride length in mammals~\cite{schilling2006sagittal}. On the robot, the phase-dependent stiffness and the longer stride both result from a reward that mainly weights forward speed. The higher speed costs more energy. The electrical power of the robot, computed from the measured currents and voltages of the eleven motor drivers, is 100--106\,W under the policy, compared with 68--86\,W under the best fixed gains. The energy efficiency, defined as the inverse of the electrical cost of transport $P_\mathrm{el}/(mgv)$ with $m=7.1$\,kg, is 4--14\% lower. The larger spine work per stride (Fig.~\ref{fig:mech})  is consistent with this higher power. Adjusting the spinal impedance can therefore increase speed without an energy benefit, as an earlier simulation study of an actuated spine also found~\cite{pouya2017spinal}.

The approach has a lower frequency limit. At 2.7\,Hz, the axial oscillation of the spine does not build up on the real robot, and the speed drops to $0.33\pm0.06$\,m/s. The simulator loses the same oscillation in 7\% of its runs with randomized parameters at 2.7\,Hz and in 40\% at 2.5\,Hz, which indicates that the oscillation is only marginally sustained at low gait frequencies. Frequencies above 3.3\,Hz were not tested, because they would require a stiffer spine than the actuators can provide. The experiments are also limited to one robot and one bounding gait with fixed foot trajectories on flat ground. In conclusion, online adjustment of spinal stiffness and damping makes bounding faster than the best fixed gains allow, and a single policy achieves this from 2.9 to 3.3\,Hz without a separate gain search at each frequency. Future work will address the energy cost and the low-frequency limit.

\bibliographystyle{IEEEtran}
\bibliography{references}

\end{document}